\documentclass[letterpaper]{article} 
\usepackage{aaai2027}  
\usepackage[hyphens]{url}  
\usepackage{graphicx} 
\usepackage{natbib}  
\usepackage{caption} 
\usepackage{algorithm}
\usepackage{algorithmic}
\usepackage{amsfonts}

\usepackage{newfloat}
\usepackage{listings}
\DeclareCaptionStyle{ruled}{labelfont=normalfont,labelsep=colon,strut=off} 
\floatstyle{ruled}
\newfloat{listing}{tb}{lst}{}
\floatname{listing}{Listing}

\usepackage{booktabs}

\newsavebox{\teaserbox}

\title{TimeResGS: Temporally Resamplable 4D Gaussian Splatting for Volumetric Video}

\author{
    Guoqing Zheng\textsuperscript{\rm 1,\rm 2}\equalcontrib,
    Zhanfeng Liao\textsuperscript{\rm 3}\equalcontrib,
    Jiajun Zhang\textsuperscript{\rm 3},
    Yunqi Gao\textsuperscript{\rm 4},\\
    Xiaowen Zhang\textsuperscript{\rm 1,\rm 2},
    Zhouchang Chen\textsuperscript{\rm 1,\rm 2},
    Wei Min\textsuperscript{\rm 5},
    Haijiang Sun\textsuperscript{\rm 1}\corresponding,
    Yebin Liu\textsuperscript{\rm 3}\corresponding
}

\affiliations{
    \textsuperscript{\rm 1}Changchun Institute of Optics, Fine Mechanics and Physics, Chinese Academy of Sciences,\\
    \textsuperscript{\rm 2}University of Chinese Academy of Sciences,
    \textsuperscript{\rm 3}Tsinghua University,
    \textsuperscript{\rm 4}Central China Normal University,
    \textsuperscript{\rm 5}Shadow AI\\
    \url{https://qingqing-ucas.github.io/TimeResGS/}
    \usebox{\teaserbox}
}

\begin{document}

\sbox{\teaserbox}{%
    \begin{minipage}{\textwidth}
        \centering
        \includegraphics[draft=false,width=\linewidth]{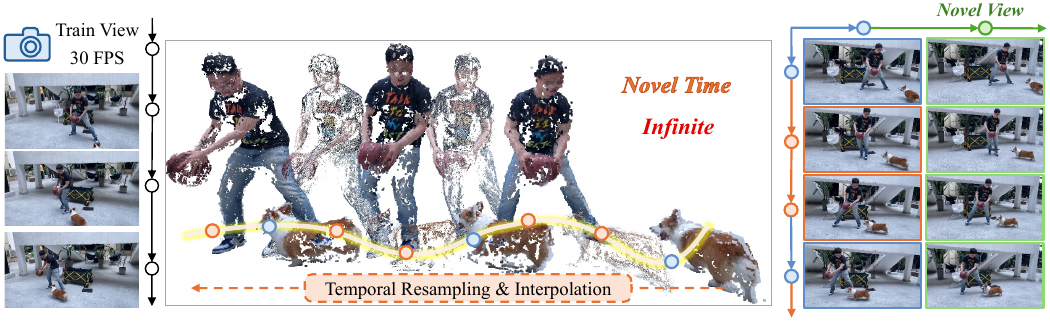}
        \captionof{figure}{Given multi-view videos captured at low frame rates, we reconstruct a temporally resamplable 4D Gaussian representation for arbitrary-time interpolation and novel-view synthesis with smooth motion and consistent geometry.}
        \label{fig:teaser}
    \end{minipage}%
}
\maketitle



\begin{abstract}
3D reconstruction becomes valuable as a renderable asset by enabling continuous novel-view rendering beyond the captured cameras.
For dynamic scenes, this capability should also extend along time, enabling rendering at arbitrary sub-frame moments for high-frame-rate playback, slow motion, and interactive control of volumetric videos. 
We present TimeResGS, a temporally resamplable 4D Gaussian representation for continuous novel-time and novel-view rendering.
Our insight is that reliable temporal resampling requires each Gaussian to persist across multiple neighboring observations and capture complex, continuous motion between them.
For motion, instead of representing the entire sequence by deforming a single canonical state  or assigning each Gaussian primitive a velocity, we introduce multiple local canonical anchors over time and warp them to query sub-frame times using a time-conditioned motion field, enabling nonlinear motion between frames.
For temporal visibility, we introduce a Beta-kernel opacity formulation that adaptively modulates each primitive's contribution within a temporal interval. This flexible profile allows each primitive to maintain sufficient temporal coverage while fading rapidly near the interval boundaries, reducing temporal trailing.
Extensive experiments on multiple benchmarks show TimeResGS outperforms prior works, producing plausible sub-frame motion, sharper details, and stronger temporal and multi-view consistency.
\end{abstract}


\section{Introduction}
Dynamic scene reconstruction aims to turn finite multi-view recordings into a renderable 4D asset. Recent advances in dynamic NeRF~\cite{mildenhall2020nerf} and 3DGS~\cite{kerbl3Dgaussians}
representations have substantially improved novel-view synthesis, yet their temporal axis remains largely tied to discrete captured timestamps, making unseen sub-frame moments difficult to render reliably. This limitation remains a major obstacle to volumetric video applications that require high-frame-rate playback, slow-motion replay, and interactive timeline control. 
Ideally, a renderable 4D asset should be continuously queryable across both viewpoints and time. 
Fig.~\ref{fig:teaser} illustrates this goal.
Dynamic NeRFs model time-varying appearance and geometry using learned deformation or scene-flow fields~\cite{NeRFPlayer,pumarola2021d,park2021nerfies,park2021hypernerf}, but their implicit formulation is computationally expensive and slow to render.
3DGS offers an explicit and efficient alternative and has become a compelling basis for dynamic scene reconstruction. 
Yet high fidelity at captured timestamps does not guarantee reliable novel-time rendering. 
At an unseen sub-frame instant, each Gaussian must determine where it should be and how much opacity it should contribute, corresponding to sub-frame motion and temporal visibility.
For motion, existing methods mainly follow two paradigms. Canonical-based methods~\cite{Wu_2024_CVPR,liang2025gaufre,liao2025hades} warp a shared representation over time, but a single canonical state must explain the entire sequence, making long-range or highly non-rigid dynamics difficult to model. Motion-based methods~\cite{yang2024real,lee2024fully,luiten2024dynamic,xu2024representing,wang2025freetimegs,li2024spacetime,liao2026sharptimegs} instead assign linear or low-order trajectories to individual primitives. These predefined forms restrict how motion direction and magnitude vary over time, limiting complex inter-frame motion. Recently, RetimeGS~\cite{wang2026retimegs} improves trajectory flexibility with splines, but relies on external optical flow and additional fitting, making it sensitive to flow errors.
For temporal visibility, existing methods commonly use Gaussian-shaped opacity functions. 
Their fixed bell-shaped profiles and long tails create a trade-off: broad profiles improve coverage across neighboring observations but leave residual opacity, whereas narrow profiles reduce leakage but weaken inter-frame support. This trade-off becomes pronounced at novel times, causing temporal trailing and ghosting.
Taken together, these limitations reveal that reliable temporal resampling requires each Gaussian to maintain sufficient support across neighboring observations, allow its motion to vary flexibly with query time, and preserve stable contributions within its valid interval while fading rapidly near the temporal boundaries. Guided by this insight, we introduce TimeResGS, a novel 4D Gaussian representation that achieves high fidelity at captured timestamps while enabling reliable rendering at arbitrary novel times.
To model sub-frame motion, we adopt a piecewise-canonical design that places multiple local canonical Gaussian anchors throughout the sequence, with each anchor modeling motion within a local temporal neighborhood to decompose long-range, complex dynamics into more tractable local deformation problems.
To propagate these local anchors to arbitrary sub-frame times, we employ a shared query-conditioned neural motion field. Given a Gaussian's canonical position and a query time, a learnable HexPlane encoder extracts spatio-temporal features, which a lightweight MLP maps to a time-conditioned displacement coefficient used to determine the Gaussian's queried position. 
This formulation models displacement as a nonlinear function of time, allowing its direction and magnitude to vary continuously and therefore capturing nonlinear motion between observed frames without prescribing a fixed trajectory form~\cite{wang2026retimegs, wang2025freetimegs, li2024spacetime}.
Beyond accurate motion, reliable temporal resampling requires each Gaussian to remain active across neighboring observations while fading rapidly near the boundaries of its valid temporal interval.
To achieve this, we introduce a compactly supported Beta-kernel opacity profile with learnable shape control, which allows the temporal extent and within-support opacity variation to be modeled flexibly.
Unlike the fixed bell-shaped Gaussian profile, the Beta kernel can maintain a relatively stable contribution within the valid interval while allowing opacity to decay rapidly near its support boundaries.
Moreover, optimization on discrete training frames may cause the effective temporal contributions of some Gaussians to collapse around individual observations.
We further introduce a Beta-kernel-aware temporal regularization that jointly discourages overly short lifespans and overly concentrated opacity profiles.
With the local-anchor representation and Beta-kernel temporal modeling, TimeResGS avoids per-frame point-cloud initialization by instantiating local Gaussian anchors only at selected timestamps, reducing initialization overhead and primitive redundancy. 
Extensive experiments on Neural3DV~\cite{li2022neural}, SelfCap~\cite{xu2024representing}, and ENeRF-Outdoor~\cite{lin2022efficient} demonstrate that TimeResGS achieves state-of-the-art performance for temporal interpolation under both standard and asynchronous multi-view capture settings, outperforming prior video interpolation
and dynamic 4D reconstruction methods, producing sharper details, more accurate geometry and motion, and stronger temporal and multi-view consistency in challenging dynamic scenes.

\section{Related Work}
\subsection{Dynamic Scene Reconstruction} 
NeRF~\cite{mildenhall2020nerf} and 3D Gaussian Splatting (3DGS)~\cite{kerbl3Dgaussians} have enabled high-quality scene reconstruction.
Their dynamic extensions employ time-conditioned neural fields, canonical-space deformation, or explicit motion modeling.
NeRF-based methods~\cite{cao2023hexplane,fridovich2023k,kim2024sync,park2021hypernerf,pumarola2021d,wang2023neural} remain computationally expensive to train and render.
Dynamic 3DGS methods typically use canonical-deformation formulations~\cite{kim20244d,liang2025gaufre,yang2024deformable} or explicit per-primitive temporal parameterizations~\cite{li2024spacetime,wang2025freetimegs,yang2024real,liao2026sharptimegs}.
Despite high-quality reconstruction, most target discrete-time rendering, limiting arbitrary-time frame interpolation and temporal resampling.
Canonical-deformation methods such as 4D-GS~\cite{Wu_2024_CVPR} and Deformable 3D Gaussians~\cite{yang2024deformable} share one Gaussian set across the sequence, making long-range and highly non-rigid dynamics difficult to model.
STGS~\cite{li2024spacetime} and FreeTimeGS~\cite{wang2025freetimegs} parameterize per-primitive motion using parametric and linear functions, respectively.
These fixed-form models constrain motion direction and magnitude over time, limiting nonlinear motion modeling at unseen timestamps.
DynMF~\cite{kratimenos2024dynmf} uses shared trajectory bases, whereas our motion field is spatially and temporally conditioned.
RetimeGS~\cite{wang2026retimegs} improves temporal flexibility with spline-based trajectories, but relying on external optical flow and additional trajectory fitting makes reconstruction sensitive to accumulated flow errors.
Jointly modeling flexible continuous motion and temporally localized visibility for high-quality arbitrary-time rendering remains challenging.
Unlike streaming methods~\cite{sun20243dgstream,wu2026streamsplat}, we focus on offline reconstruction for temporal resampling.

\begin{figure*}[t]
  \centering
  \includegraphics[width=\textwidth]{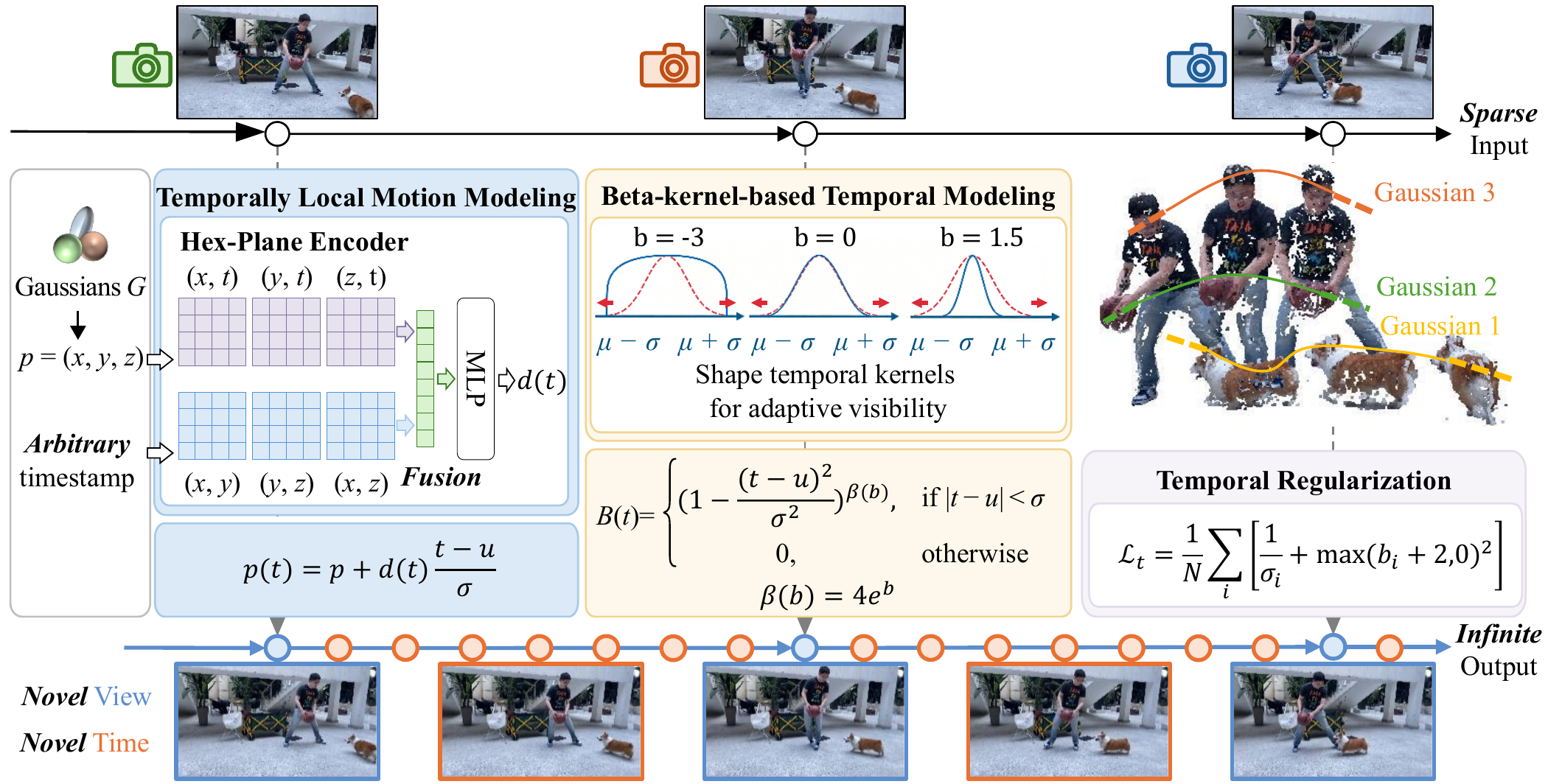}
  \caption{Overview of the proposed framework. Given sparse multi-view dynamic videos, we initialize temporally local Gaussian anchors, propagate them to arbitrary timestamps using a time-conditioned motion field, model their temporal visibility with adaptive Beta kernels, and regularize their temporal responses for continuous novel-view and novel-time rendering.}
  \label{fig:pipeline}
\end{figure*}
\subsection{Generation-Based Interpolation Methods} 
Video frame interpolation methods synthesize intermediate frames between observed images.
Motion-based approaches estimate optical flow, intermediate motion, or feature transformations to warp or blend neighboring frames~\cite{hu2024iq,jiang2018super,li2023amt,liu2024sparse,wu2024perception,lew2024disentangled,kong2022ifrnet,zhang2023extracting,zhong2024clearer}.
Although effective, these image-space methods remain sensitive to large motion, occlusion, motion ambiguity, and complex non-rigid deformation.
Recent diffusion-based methods leverage learned generative priors to synthesize plausible intermediate content under challenging motion~\cite{jain2024video,shen2024dreammover,voleti2022mcvd,xing2024tooncrafter,xing2024dynamicrafter,zhu2024generative}.
However, these 2D methods lack explicit multi-view geometry constraints and may generate inconsistent appearance or structure, limiting their applicability to temporally resamplable 4D reconstruction.
Beyond 2D frame interpolation, diffusion models have been applied to 3D and 4D reconstruction to synthesize additional views from sparse inputs~\cite{gao2024cat3d,jin2025diffuman4d} or provide learned priors~\cite{wu2024reconfusion,wynn2023diffusionerf}.
Recently, 4DSloMo~\cite{chen20254dslomo} uses a generative model to densify asynchronously captured multi-view observations.
However, the generated content may deviate from the real scene and violate multi-view consistency.

\section{Method}
Given multi-view videos of a dynamic scene, our goal is to reconstruct a spatio-temporally continuous 4D Gaussian scene representation that supports novel-view rendering and temporal resampling from arbitrary viewpoints at arbitrary timestamps.
As illustrated in Fig.~\ref{fig:pipeline}, TimeResGS propagates temporally local Gaussian anchors to arbitrary query times using a spatio-temporally conditioned motion field, models their temporal visibility using adaptive Beta-kernel opacity profiles, and regularizes their temporal supports and profile shapes to prevent overly localized temporal responses.

\subsection{Temporally Local Motion Modeling} 
\label{sec:motion}
Arbitrary-time rendering requires estimating the position of each Gaussian primitive at timestamps unseen during training. A single global canonical representation forces the same primitives to explain motion throughout the entire sequence, making long-range and complex dynamics difficult to model. We instead initialize separate Gaussian sets from selected frames and treat them as temporally local canonical anchors. This formulation decomposes long-range trajectory modeling into shorter anchor-relative motion problems.

\subsubsection{Time-Conditioned Motion Field.}
Given the temporally local anchors, we model the anchor-relative motion of each Gaussian primitive within its temporal support. 
Our design is motivated by the local coherence of scene motion: Gaussian primitives that are close in space and time often lie on the same surface or moving part and therefore exhibit correlated motion.
Accordingly, a suitable motion representation should capture continuous and nonlinear temporal variations while preserving such local spatio-temporal coherence. We therefore adopt a multi-resolution HexPlane~\cite{cao2023hexplane} representation, in which neighboring Gaussians query nearby or overlapping feature regions and obtain correlated spatio-temporal features, providing an implicit local-coherence prior for motion prediction.

Specifically, let $G_i$ denote the $i$-th Gaussian primitive with position
$\mathbf{p}_i=(x_i,y_i,z_i)$. Given a normalized query timestamp $t$, we
construct its spatio-temporal query coordinate as
$\mathbf{q}_i(t)=(x_i,y_i,z_i,t)$. The HexPlane encoder $\mathcal{H}$
factorizes the 4D spatio-temporal domain into six learnable 2D feature
planes corresponding to $(x,y)$, $(x,z)$, $(y,z)$, $(x,t)$, $(y,t)$, and
$(z,t)$. At each resolution level, $\mathbf{q}_i(t)$ is projected onto
these planes, where the corresponding features are queried through
bilinear interpolation. The queried plane features are then fused, and
the features from different resolution levels are concatenated to form
the spatio-temporal representation
$\mathbf{h}_i(t)=\mathcal{H}(\mathbf{p}_i,t)$.
A lightweight MLP $\phi_h$ then decodes this representation into a
time-conditioned displacement coefficient
$\mathbf{d}_i(t)$: 
\begin{equation}
    \mathbf{d}_i(t) = \phi_h\bigl(\mathbf{h}_i(t)\bigr).
\end{equation}
This implicit spatio-temporal motion field allows motion direction and magnitude to vary nonlinearly with query time. The predicted displacement coefficient is used to propagate each primitive from its anchor position to the queried time.
\subsubsection{Local-Anchor Motion Formulation.}
To model Gaussian motion at arbitrary continuous timestamps, following
lifespan-aware motion modeling~\cite{liao2026sharptimegs}, we associate
each Gaussian primitive $G_i$ with a learnable temporal anchor $u_i$ and
a lifespan $\sigma_i$, which define its reference
timestamp and local temporal support, respectively. Given an arbitrary query timestamp $t$, the time-conditioned displacement coefficient $\mathbf{d}_i(t)$ is scaled by the normalized temporal offset $(t-u_i)/\sigma_i$ to obtain the displacement from the anchor. The queried position is therefore defined as follows:
\begin{equation}
\mathbf{p}_i(t)
=
\mathbf{p}_i
+
\mathbf{d}_i(t)
\frac{t-u_i}{\sigma_i},
\label{eq:local_anchor_motion}
\end{equation}
where $\mathbf{p}_i=(x_i,y_i,z_i)$ denotes the position of the primitive at its anchor timestamp $u_i$. 
We normalize the temporal offset from the anchor by the primitive's lifespan, mapping different temporal supports to a common local time scale.

\subsection{Beta-Kernel-Based Temporal Visibility Modeling}
\label{sec:beta}
Existing methods commonly model time-dependent opacity using Gaussian kernels. 
In particular, a broad Gaussian temporal kernel improves coverage across neighboring observations but retains residual opacity far from its center, causing temporal trailing or ghosting. Conversely, a narrow kernel reduces such leakage but may provide insufficient inter-frame support, leading to missing content or blur at novel times.
To address this trade-off, we introduce a compactly supported Beta-kernel visibility model with separate control over its temporal support and within-support profile. This flexibility allows each primitive to cover neighboring observations, maintain relatively stable contributions within its valid interval, and attenuate rapidly near the support boundaries.

\subsubsection{Beta Kernel.} 
We adopt a Beta-kernel function to parameterize the within-support temporal visibility profile of each Gaussian primitive.
Within the temporal support, $x=((t-u_i)/\sigma_i)^2 \in [0,1]$ denotes the squared normalized offset from the anchor.
Inspired by the Beta distribution~\cite{johnson1994continuous}, the
kernel for Gaussian primitive $G_i$ is defined as follows:
\begin{equation}
B(x;b_i)
=
(1-x)^{\beta(b_i)},
\qquad
\beta(b_i)=4e^{b_i},
\label{eq:beta_kernel}
\end{equation}
where $b_i$ is a primitive-specific learnable shape parameter. As shown in Fig.~\ref{fig:pipeline}, a smaller
$b_i$ produces a broader and relatively flatter response over most of the temporal support.
Together with the compact support of the kernel, it maintains stable contributions across neighboring observations while rapidly decaying to zero near the support boundaries.

\subsubsection{Beta Kernel Temporal Visibility.}
At rendering time, we use the Beta kernel to modulate the base opacity of each Gaussian primitive. Specifically, for Gaussian primitive $G_i$ with the base opacity $o_i$, its effective opacity at query timestep $t$ is defined as follows:
\begin{equation}
o_i(t)
=
o_i B_i(t),
\end{equation}
where $B_i(t)$ denotes its time-dependent visibility weight. Using the
temporal anchor $u_i$ and lifespan parameter $\sigma_i$ introduced above,
we map the squared normalized temporal distance to the Beta kernel.

To enable different Gaussian primitives to adjust their temporal response
profiles according to their dynamic characteristics, we use a learnable
shape parameter $b_i$ for each primitive. The resulting compactly supported
visibility weight takes the following form:
\begin{equation}
B_i(t)=
\left\{
\begin{array}{@{}l@{\;}l@{}}
\displaystyle
\left(
1-\frac{(t-u_i)^2}{\sigma_i^2}
\right)^{\beta(b_i)},
& \mathrm{if}\ |t-u_i|<\sigma_i, \\[2mm]
0,
& \mathrm{otherwise},
\end{array}
\right.
\label{eq:beta_temporal}
\end{equation}
where, $u_i$ determines the peak timestamp, while $\sigma_i>0$ defines
the finite temporal support
$[u_i-\sigma_i,u_i+\sigma_i]$. The primitive-specific parameter $b_i$
controls the opacity profile within this support through $\beta(b_i)$.
Consequently, the motion field determines where a primitive is located
at time $t$, whereas the Beta kernel determines whether and how strongly
it contributes to rendering.

\subsection{Training}
\label{sec:optimization}
\subsubsection{Initialization.}

To instantiate the temporally local representation, we initialize Gaussian primitives from every other observed frame rather than from every timestep, as in FreeTimeGS~\cite{wang2025freetimegs}. 
Each selected frame's timestamp defines the temporal center $u_i$.
We initialize Gaussian positions from an SfM-derived point cloud and set the lifespan parameter $\sigma_i$ to cover five consecutive frames.
Consequently, the supports of neighboring anchors substantially overlap, providing continuous temporal coverage and cross-frame supervision while reducing the redundancy of per-frame initialization. The remaining Gaussian attributes, including scale, rotation, base opacity, and spherical harmonic coefficients, follow the standard 3DGS initialization~\cite{kerbl3Dgaussians}.
For the time-conditioned motion field, the spatio-temporal feature planes $\mathcal{H}$ are initialized following HexPlane~\cite{cao2023hexplane}, and the motion-decoding MLP is initialized using Xavier uniform initialization. All Beta-kernel shape parameters $b_i$ are initialized as zero.

\begin{figure*}[t]
  \centering
  \includegraphics[width=\textwidth]{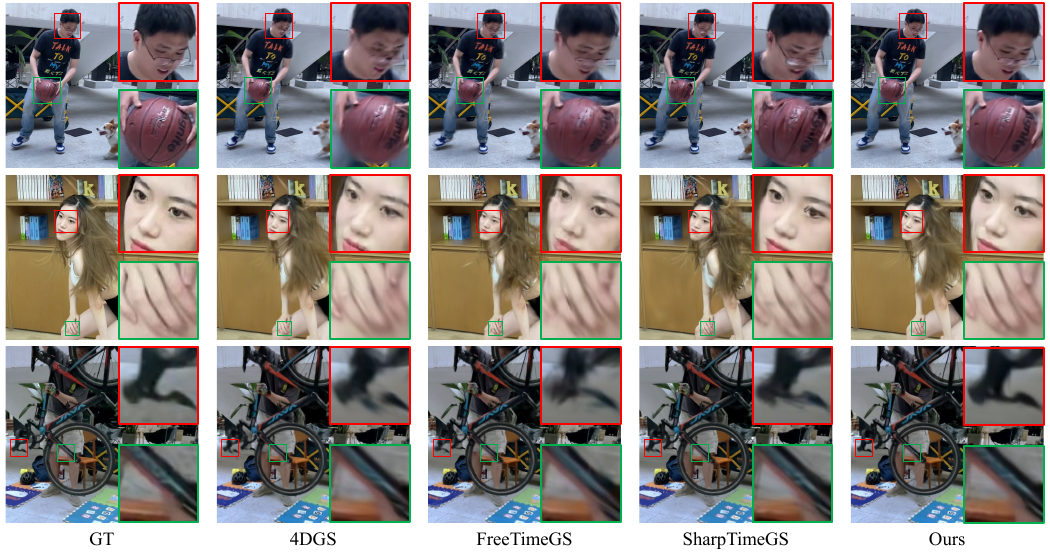}
  \caption{Qualitative comparisons with dynamic 4D Gaussian reconstruction methods on SelfCap~\cite{xu2024representing}. 
  Our method achieves more accurate geometry and finer appearance details under large motion.}
  \label{fig:novelview}
\end{figure*}

\subsubsection{Beta-Kernel Aware Temporal Regularization.}
Since supervision is available only at discrete training timestamps, some Gaussian primitives may overfit individual frames by learning overly short lifespans or sharply concentrated Beta-kernel profiles. Such temporally collapsed responses weaken cross-frame supervision and leave insufficient support at unseen timestamps, degrading interpolation quality and causing missing content or flickering during temporal resampling.
To encourage each Gaussian primitive to remain valid over a sufficiently long yet reasonable temporal range, we introduce the following temporal regularization:
\begin{equation}
\mathcal{L}_t =
\frac{1}{N}
\sum_{i=1}^{N}
\left[
\frac{1}{\sigma_i}
+
\max\left(b_i+2,0\right)^2
\right],
\end{equation}
where, $N$ denotes the number of Gaussian primitives, while $\sigma_i$ and $b_i$ denote the lifespan and Beta-kernel shape parameters of $G_i$. 
The first term discourages small $\sigma_i$, promoting longer temporal supports across neighboring observations. 
The second term penalizes $b_i$, encouraging broader, relatively flat-topped opacity profiles within the finite support.
The two terms prevent temporal responses from collapsing around individual frames, providing stronger cross-frame supervision and more reliable coverage at novel timestamps.

\subsubsection{Optimization Objective.}
We jointly optimize the Gaussian attributes, time-conditioned motion field, and Beta-kernel visibility parameters using image reconstruction losses~\cite{wang2004image,zhang2018the} and the proposed temporal regularization. 
Given a rendered image $\tilde{I}$ and its ground-truth observation $I_{\mathrm{gt}}$, the overall objective is defined as follows:
\begin{equation}
\begin{array}{ll}
\mathcal{L} = &
\lambda_1 \mathcal{L}_1(\tilde{I}, I_{\mathrm{gt}})
+
\lambda_s \mathcal{L}_{\mathrm{SSIM}}(\tilde{I}, I_{\mathrm{gt}})
\\
&
+
\lambda_p \mathcal{L}_{\mathrm{LPIPS}}(\tilde{I}, I_{\mathrm{gt}})
+
\lambda_t \mathcal{L}_t,
\end{array}
\end{equation}
we set $\lambda_{1}=0.8$, $\lambda_{s}=0.2$, $\lambda_{p}=0.01$ and $\lambda_{t}=0.001$. 
During optimization, we follow the Gaussian densification strategy of SharpTimeGS~\cite{liao2026sharptimegs}, using cloning, splitting, and pruning to progressively adapt the number and spatial distribution of Gaussian primitives. 

\begin{figure*}[t]
  \centering
  \includegraphics[width=\textwidth]{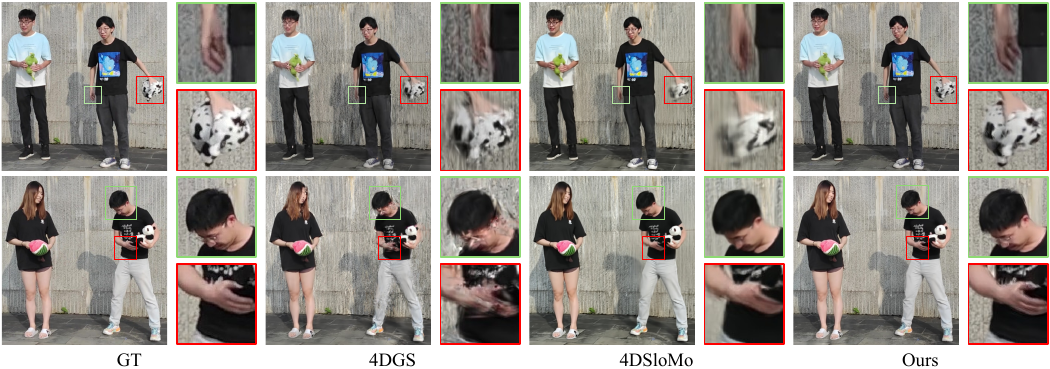}
  \caption{Qualitative comparisons under the asynchronous novel-view interpolation setting on ENeRF-Outdoor~\cite{lin2022efficient}. Our method more accurately captures dynamic motion and preserves sharper details under large temporal gaps.}
  \label{fig:async}
\end{figure*}

\newcounter{interpolationpanel}[table]
\renewcommand{\theinterpolationpanel}{\thetable(\alph{interpolationpanel})}

\begin{table*}[!ht]
  \centering
  \normalsize
  \setlength{\tabcolsep}{3pt}
  \begin{tabular*}{\textwidth}{@{}l@{\extracolsep{\fill}}*{9}{c}@{}}
    \toprule
    & \multicolumn{3}{c}{SelfCap}
    & \multicolumn{3}{c}{ENeRF-Outdoor}
    & \multicolumn{3}{c}{Neural3DV} \\
    \cmidrule(lr){2-4}\cmidrule(lr){5-7}\cmidrule(lr){8-10}
    Method
    & PSNR$\uparrow$ & SSIM$\uparrow$ & LPIPS$\downarrow$
    & PSNR$\uparrow$ & SSIM$\uparrow$ & LPIPS$\downarrow$
    & PSNR$\uparrow$ & SSIM$\uparrow$ & LPIPS$\downarrow$ \\
    \midrule
    \multicolumn{10}{@{}l}{\textit{(a) Novel-view temporal interpolation}} \\
    4DGS
      & 23.01 & 0.818 & 0.182
      & 22.12 & 0.809 & 0.161
      & 30.73 & 0.912 & 0.178 \\
    FreeTimeGS
      & 23.25 & 0.791 & 0.191
      & 22.74 & 0.814 & 0.192
      & 30.70 & 0.925 & 0.146 \\
    SharpTimeGS
      & 24.46 & 0.831 & 0.190
      & 23.08 & 0.832 & 0.158
      & 31.02 & 0.925 & 0.138 \\
    Ours
      & \textbf{25.43} & \textbf{0.839} & \textbf{0.161}
      & \textbf{24.23} & \textbf{0.886} & \textbf{0.145}
      & \textbf{31.46} & \textbf{0.936} & \textbf{0.132} \\
    \midrule
    \multicolumn{10}{@{}l}{\textit{(b) Asynchronous novel-view interpolation}} \\
    4DGS
      & 25.30 & 0.807 & 0.167
      & 20.97 & 0.456 & 0.301
      & 29.99 & 0.928 & 0.252 \\
    4DSloMo
      & 23.14 & 0.766 & 0.225
      & 21.67 & 0.523 & 0.288
      & 33.48 & 0.951 & 0.134 \\
    Ours
      & \textbf{26.21} & \textbf{0.836} & \textbf{0.144}
      & \textbf{24.36} & \textbf{0.881} & \textbf{0.123}
      & \textbf{33.51} & \textbf{0.955} & \textbf{0.127} \\
    \midrule
    \multicolumn{10}{@{}l}{\textit{(c) Frame interpolation at training viewpoints}} \\
    FCVG
      & 28.40 & 0.705 & 0.155
      & 27.02 & 0.619 & 0.236
      & 31.63 & 0.908 & 0.186 \\
    MoMo
      & 32.32 & 0.942 & 0.045
      & 32.07 & 0.951 & 0.048
      & 33.60 & 0.954 & 0.052 \\
    Ours
      & \textbf{34.98} & \textbf{0.963} & \textbf{0.038}
      & \textbf{34.69} & \textbf{0.968} & \textbf{0.031}
      & \textbf{34.94} & \textbf{0.957} & \textbf{0.049} \\
    \bottomrule
  \end{tabular*}
  \caption{Interpolation on SelfCap~\cite{xu2024representing}, ENeRF-Outdoor~\cite{lin2022efficient}, and Neural3DV~\cite{li2022neural}.
    Panel (a) evaluates held-out views at interpolated timestamps. In (b), each training camera retains one frame in four, with offsets staggered across views. In (c), our method uses multiple views. FCVG~\cite{zhu2024generative} and MoMo~\cite{lew2024disentangled} use single-view sequences. Bold marks the best score for each metric within each dataset and setting.}
  \label{tab:interpolation}
  \refstepcounter{interpolationpanel}\label{tab:novelview}
  \refstepcounter{interpolationpanel}\label{tab:async}
  \refstepcounter{interpolationpanel}\label{tab:2dvideo}
\end{table*}

\section{Experiment}
\subsection{Experimental Settings}
\subsubsection{Datasets.} 
We evaluate our method on Neural3DV~\cite{li2022neural}, SelfCap~\cite{xu2024representing}, and ENeRF-Outdoor~\cite{lin2022efficient}. Following FreeTimeGS~\cite{wang2025freetimegs}, we use the first 300 frames of each Neural3DV and ENeRF-Outdoor sequence and six 60-frame SelfCap scenes. We apply 2× temporal downsampling, using alternating frames for training and the remainder for evaluation. We construct asynchronous datasets following 4DSloMo~\cite{chen20254dslomo}.

\subsubsection{Metrics.} 
We evaluate rendering quality using three widely adopted image-based metrics: Peak Signal-to-Noise Ratio (PSNR), Structural Similarity Index (SSIM)~\cite{wang2004image}, and Learned Perceptual Image Patch Similarity (LPIPS)~\cite{zhang2018the}. 

\subsubsection{Baselines.} 
For novel-view temporal interpolation, we compare our method with SharpTimeGS~\cite{liao2026sharptimegs}, FreeTimeGS~\cite{wang2025freetimegs}, and 4DGS~\cite{yang2024real}. Under asynchronous capture, we compare against 4DGS and 4DSloMo~\cite{chen20254dslomo}, a generation-based reconstruction method. On the training views, we compare with 2D video interpolation methods, including MoMo~\cite{lew2024disentangled} and FCVG~\cite{zhu2024generative}.

\begin{figure*}[t]
  \centering
  \includegraphics[width=\textwidth]{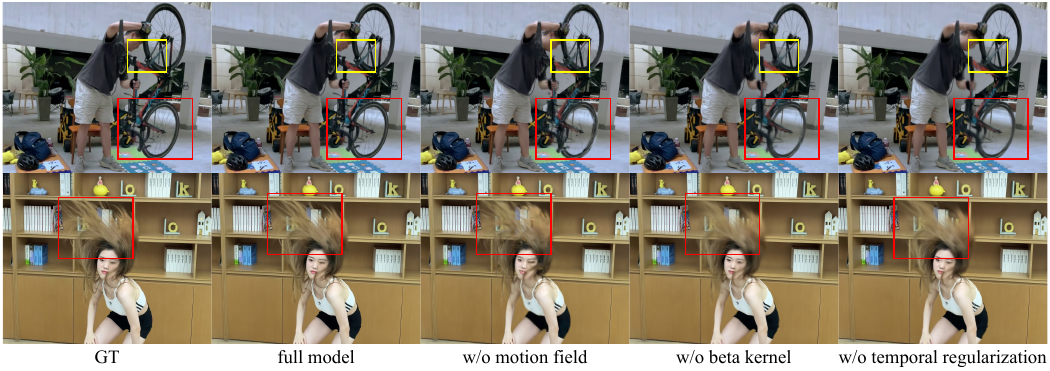}
  \caption{Qualitative results of the ablation study on SelfCap. Removing each proposed component leads to degraded reconstruction quality, especially in fast-motion and occluded regions.}
  \label{fig:abl}
\end{figure*}

\subsection{Results and Comparisons}
To evaluate the proposed temporal resampling method, we conduct experiments on novel-view temporal interpolation, asynchronous novel-view interpolation, and training-view frame interpolation. 
We compare our method with state-of-the-art dynamic 4D Gaussian reconstruction methods and 2D video frame interpolation methods.
Experimental results demonstrate that our method achieves superior rendering quality, temporal coherence, and multi-view consistency.

\subsubsection{Novel-View Temporal Interpolation.} 
We evaluate our method on test views at interpolated timestamps and compare it with representative dynamic 4D Gaussian reconstruction methods, including 4DGS~\cite{yang2024real}, FreeTimeGS~\cite{wang2025freetimegs} and SharpTimeGS~\cite{liao2026sharptimegs}. Qualitative and quantitative results are shown in Fig.~\ref{fig:novelview} and Tab.~\ref{tab:novelview}. 
Our method achieves superior performance across all evaluation metrics. 
Dynamic 4D Gaussian reconstruction methods lack effective constraints at unseen intermediate timestamps, resulting in noticeable temporal artifacts for fast-moving objects (e.g., the basketball).
In contrast, our continuous motion and temporal visibility modeling enables more accurate geometry and temporal consistency.

\subsubsection{Asynchronous Novel-View Interpolation.} 
We further evaluate our method under an asynchronous camera setting and compare it with representative baselines, including 4DGS~\cite{yang2024real} and 4DSloMo~\cite{chen20254dslomo}. 
Each training camera retains only one quarter of the original frames with staggered temporal offsets across different views, resulting in highly sparse and asynchronous observations. 
Qualitative and quantitative results are shown in Fig.~\ref{fig:async} and Tab.~\ref{tab:async}. 
4DGS degrades under sparse per-timestamp observations (e.g., hand), while 4DSloMo may introduce additional reconstruction errors (e.g., head) when the generation quality is poor. In contrast, our method leverages observations from neighboring timestamps to compensate for sparse views at the current timestamp, without relying on generative completion of sparse observations.

\subsubsection{Training-View Frame Interpolation.}
To further evaluate the frame interpolation capability, we compare it with 2D video frame interpolation methods on the training views.
Quantitative results are reported in Tab.~\ref{tab:2dvideo}. MoMo~\cite{lew2024disentangled}, which relies on optical-flow-based motion modeling, produces ghosting in occluded regions, while FCVG~\cite{zhu2024generative} may introduce generation artifacts in fast-moving regions.
In contrast, our 3D-consistent representation leverages multi-view information to produce higher-fidelity and spatiotemporally coherent interpolation results.

\subsection{Ablation Studies}
We ablate the three components on SelfCap~\cite{xu2024representing}. As shown in Tab.~\ref{tab:abl} and Fig.~\ref{fig:abl}, removing any component degrades reconstruction and interpolation quality.

\subsubsection{Ablation on motion field modeling.}
The "w/o motion field" variant replaces the proposed time-conditioned motion field with a fixed velocity for each Gaussian primitive.
Since fixed velocities cannot adequately model complex nonlinear motion, this variant tends to produce inaccurate Gaussian positions.
Our motion field dynamically predicts time-conditioned displacement coefficients from spatio-temporal features, improving position and motion estimation accuracy.

\subsubsection{Ablation on Beta-kernel temporal visibility modeling.}
The "w/o beta kernel" variant replaces the proposed Beta kernel with a Gaussian kernel for temporal visibility modeling. Due to the long-tailed response of the Gaussian kernel, Gaussian primitives may still make erroneous contributions at interpolation timestamps far from their temporal centers, thereby introducing artifacts. In contrast, the proposed Beta kernel provides more flexible control over the temporal visibility of Gaussian primitives, reducing interpolation artifacts.

\subsubsection{Ablation on temporal regularization.}
The "w/o temporal regularization" variant removes the proposed Beta-kernel-aware regularization. Without it, Gaussian primitives may learn overly short lifespans and concentrated temporal responses, causing artifacts at unseen timestamps. The proposed regularization improves interpolation quality.

\begin{table}[!ht]
  \centering
  \begin{tabular}{@{}lccc@{}}
    \toprule
    Method & PSNR$\uparrow$ & SSIM$\uparrow$ & LPIPS$\downarrow$ \\
    \midrule
    w/o motion field & 23.83 & 0.781 & 0.216 \\
    w/o beta kernel & 23.07 & 0.798 & 0.193 \\
    w/o temporal regularization & 24.61 & 0.806 & 0.179 \\
    Full model & \textbf{25.38} & \textbf{0.823} & \textbf{0.154} \\
    \bottomrule
  \end{tabular}
  \caption{Ablation study on a subset of SelfCap~\cite{xu2024representing}. Our full model achieves the best rendering quality for both novel-view synthesis and temporal interpolation.}
  \label{tab:abl}
\end{table}

\section{Discussion}
We reconstruct a temporally resamplable 4D Gaussian representation from low-frame-rate multi-view videos. Querying Gaussian positions and opacities enables novel-view rendering at any intermediate time. Reconstruction quality may degrade slightly with extremely sparse views or exceptionally fast motion, motivating future work on robustness.

\section*{Acknowledgments}
This work was supported in part by the National Natural Science Foundation of China under Grant Nos. 62535017, 62475255, 62401538 and 62125107.

\bibliography{aaai2027}

@inproceedings{cao2023hexplane,
  author      = {Cao, Ang and Johnson, Justin},
  title       = {{HexPlane: A Fast Representation for Dynamic Scenes}},
  year        = {2023},
  booktitle   = {CVPR 2023},
  pages       = {130--141},
  publisher   = {IEEE}
}

@inproceedings{chen20254dslomo,
  author      = {Chen, Yutian and Guo, Shi and Yang, Tianshuo and Ding, Lihe and Yu, Xiuyuan and Gu, Jinwei and Xue, Tianfan},
  title       = {{4DSloMo: 4D Reconstruction for High Speed Scene with Asynchronous Capture}},
  year        = {2025},
  booktitle   = {SIGGRAPH Asia 2025},
  pages       = {75:1--75:11},
  publisher   = {ACM}
}

@inproceedings{yang2024deformable,
  author    = {Yang, Ziyi and Gao, Xinyu and Zhou, Wen and Jiao, Shaohui
               and Zhang, Yuqing and Jin, Xiaogang},
  title     = {{Deformable 3D Gaussians for High-Fidelity Monocular Dynamic Scene Reconstruction}},
  year      = {2024},
  booktitle = {CVPR 2024},
  pages     = {20331--20341},
  publisher = {IEEE}
}

@inproceedings{fridovich2023k,
  author      = {Fridovich-Keil, Sara and Meanti, Giacomo and Warburg, Frederik Rahb{\ae}k and Recht, Benjamin and Kanazawa, Angjoo},
  title       = {{K-Planes: Explicit Radiance Fields in Space, Time, and Appearance}},
  year        = {2023},
  booktitle   = {CVPR 2023},
  pages       = {12479--12488},
  publisher   = {IEEE}
}

@inproceedings{gao2024cat3d,
  author      = {Gao, Ruiqi and Ho{\l}y\'nski, Aleksander and Henzler, Philipp and Brussee, Arthur and Martin-Brualla, Ricardo and Srinivasan, Pratul and Barron, Jonathan T. and Poole, Ben},
  title       = {{CAT3D: Create Anything in 3D with Multi-View Diffusion Models}},
  year        = {2024},
  booktitle   = {NeurIPS 2024},
  volume      = {37},
  pages       = {75468--75494},
  publisher   = {Curran Associates}
}

@inproceedings{hu2024iq,
  author      = {Hu, Mengshun and Jiang, Kui and Zhong, Zhihang and Wang, Zheng and Zheng, Yinqiang},
  title       = {{IQ-VFI: Implicit Quadratic Motion Estimation for Video Frame Interpolation}},
  year        = {2024},
  booktitle   = {CVPR 2024},
  pages       = {6410--6419},
  publisher   = {IEEE}
}

@inproceedings{jain2024video,
  author      = {Jain, Siddhant and Watson, Daniel and Tabellion, Eric and Ho{\l}y\'nski, Aleksander and Poole, Ben and Kontkanen, Janne},
  title       = {{Video Interpolation with Diffusion Models}},
  year        = {2024},
  booktitle   = {CVPR 2024},
  pages       = {7341--7351},
  publisher   = {IEEE}
}

@inproceedings{jiang2018super,
  author      = {Jiang, Huaizu and Sun, Deqing and Jampani, Varun and Yang, Ming-Hsuan and Learned-Miller, Erik and Kautz, Jan},
  title       = {{Super SloMo: High Quality Estimation of Multiple Intermediate Frames for Video Interpolation}},
  year        = {2018},
  booktitle   = {CVPR 2018},
  pages       = {9000--9008},
  publisher   = {IEEE}
}

@inproceedings{jin2025diffuman4d,
  author      = {Jin, Yudong and Peng, Sida and Wang, Xuan and Xie, Tao and Xu, Zhen and Yang, Yifan and Shen, Yujun and Bao, Hujun and Zhou, Xiaowei},
  title       = {{Diffuman4D: 4D Consistent Human View Synthesis from Sparse-View Videos with Spatio-Temporal Diffusion Models}},
  year        = {2025},
  booktitle   = {ICCV 2025},
  pages       = {11047--11057},
  publisher   = {IEEE}
}

@book{johnson1994continuous,
  author      = {Johnson, Norman L and Kotz, Samuel and Balakrishnan, Narayanaswamy},
  title       = {{Continuous Univariate Distributions}},
  year        = {1994},
  volume      = {1},
  publisher   = {Wiley},
  edition     = {2nd},
  address     = {New York, NY, USA}
}

@article{kerbl3Dgaussians,
  author      = {Kerbl, Bernhard and Kopanas, Georgios and Leimkuehler, Thomas and Drettakis, George},
  title       = {{3D Gaussian Splatting for Real-Time Radiance Field Rendering}},
  year        = {2023},
  journal     = {ACM TOG},
  volume      = {42},
  number      = {4},
  pages       = {139:1--139:14}
}

@inproceedings{kim20244d,
  author      = {Kim, Mijeong and Lim, Jongwoo and Han, Bohyung},
  title       = {{4D Gaussian Splatting in the Wild with Uncertainty-Aware Regularization}},
  year        = {2024},
  booktitle   = {NeurIPS 2024},
  volume      = {37},
  pages       = {129209--129226},
  publisher   = {Curran Associates}
}

@inproceedings{kim2024sync,
  author      = {Kim, Seoha and Bae, Jeongmin and Yun, Youngsik and Lee, Hahyun and Bang, Gun and Uh, Youngjung},
  title       = {{Sync-NeRF: Generalizing Dynamic NeRFs to Unsynchronized Videos}},
  year        = {2024},
  booktitle   = {AAAI 2024},
  volume      = {38},
  pages       = {2777--2785},
  publisher   = {AAAI Press}
}

@inproceedings{kong2022ifrnet,
  author      = {Kong, Lingtong and Jiang, Boyuan and Luo, Donghao and Chu, Wenqing and Huang, Xiaoming and Tai, Ying and Wang, Chengjie and Yang, Jie},
  title       = {{IFRNet: Intermediate Feature Refine Network for Efficient Frame Interpolation}},
  year        = {2022},
  booktitle   = {CVPR 2022},
  pages       = {1969--1978},
  publisher   = {IEEE}
}

@inproceedings{kratimenos2024dynmf,
  author      = {Kratimenos, Agelos and Lei, Jiahui and Daniilidis, Kostas},
  title       = {{DynMF: Neural Motion Factorization for Real-Time Dynamic View Synthesis with 3D Gaussian Splatting}},
  year        = {2024},
  booktitle   = {ECCV 2024},
  pages       = {252--269},
  publisher   = {Springer}
}

@inproceedings{lee2024fully,
  author      = {Lee, Junoh and Won, Changyeon and Jung, Hyunjun and Bae, Inhwan and Jeon, Hae-Gon},
  title       = {{Fully Explicit Dynamic Gaussian Splatting}},
  year        = {2024},
  booktitle   = {NeurIPS 2024},
  volume      = {37},
  pages       = {5384--5409},
  publisher   = {Curran Associates}
}

@inproceedings{lew2024disentangled,
  author      = {Lew, Jaihyun and Choi, Jooyoung and Shin, Chaehun and Jung, Dahuin and Yoon, Sungroh},
  title       = {{Disentangled Motion Modeling for Video Frame Interpolation}},
  year        = {2025},
  booktitle   = {AAAI 2025},
  volume      = {39},
  pages       = {4607--4615},
  publisher   = {AAAI Press}
}

@inproceedings{li2022neural,
  author      = {Li, Tianye and Slavcheva, Mira and Zollh\"ofer, Michael and Green, Simon and Lassner, Christoph and Kim, Changil and Schmidt, Tanner and Lovegrove, Steven and Goesele, Michael and Newcombe, Richard and Lv, Zhaoyang},
  title       = {{Neural 3D Video Synthesis from Multi-View Video}},
  year        = {2022},
  booktitle   = {CVPR 2022},
  pages       = {5521--5531},
  publisher   = {IEEE}
}

@inproceedings{li2023amt,
  author      = {Li, Zhen and Zhu, Zuo-Liang and Han, Ling-Hao and Hou, Qibin and Guo, Chun-Le and Cheng, Ming-Ming},
  title       = {{AMT: All-Pairs Multi-Field Transforms for Efficient Frame Interpolation}},
  year        = {2023},
  booktitle   = {CVPR 2023},
  pages       = {9801--9810},
  publisher   = {IEEE}
}

@inproceedings{li2024spacetime,
  author      = {Li, Zhan and Chen, Zhang and Li, Zhong and Xu, Yi},
  title       = {{Spacetime Gaussian Feature Splatting for Real-Time Dynamic View Synthesis}},
  year        = {2024},
  booktitle   = {CVPR 2024},
  pages       = {8508--8520},
  publisher   = {IEEE}
}

@inproceedings{liang2025gaufre,
  author      = {Liang, Yiqing and Khan, Numair and Li, Zhengqin and Nguyen-Phuoc, Thu H and Lanman, Douglas and Tompkin, James and Xiao, Lei},
  title       = {{GauFRe: Gaussian Deformation Fields for Real-Time Dynamic Novel View Synthesis}},
  year        = {2025},
  booktitle   = {WACV 2025},
  pages       = {2642--2652},
  publisher   = {IEEE}
}

@inproceedings{liao2026sharptimegs,
  author      = {Liao, Zhanfeng and Zhang, Jiajun and Tu, Hanzhang and Wang, Zhixi and Gao, Yunqi and Zhang, Hongwen and Liu, Yebin},
  title       = {{SharpTimeGS: Sharp and Stable Dynamic Gaussian Splatting via Lifespan Modulation}},
  year        = {2026},
  booktitle   = {CVPR 2026},
  pages       = {11798--11807},
  publisher   = {IEEE}
}

@inproceedings{lin2022efficient,
  author      = {Lin, Haotong and Peng, Sida and Xu, Zhen and Yan, Yunzhi and Shuai, Qing and Bao, Hujun and Zhou, Xiaowei},
  title       = {{Efficient Neural Radiance Fields for Interactive Free-Viewpoint Video}},
  year        = {2022},
  booktitle   = {SIGGRAPH Asia 2022},
  pages       = {39:1--39:9},
  publisher   = {ACM}
}

@inproceedings{liu2024sparse,
  author      = {Liu, Chunxu and Zhang, Guozhen and Zhao, Rui and Wang, Limin},
  title       = {{Sparse Global Matching for Video Frame Interpolation with Large Motion}},
  year        = {2024},
  booktitle   = {CVPR 2024},
  pages       = {19125--19134},
  publisher   = {IEEE}
}

@inproceedings{luiten2024dynamic,
  author      = {Luiten, Jonathon and Kopanas, Georgios and Leibe, Bastian and Ramanan, Deva},
  title       = {{Dynamic 3D Gaussians: Tracking by Persistent Dynamic View Synthesis}},
  year        = {2024},
  booktitle   = {3DV 2024},
  pages       = {800--809},
  publisher   = {IEEE}
}

@inproceedings{mildenhall2020nerf,
  author      = {Mildenhall, Ben and Srinivasan, Pratul P. and Tancik, Matthew and Barron, Jonathan T. and Ramamoorthi, Ravi and Ng, Ren},
  title       = {{NeRF: Representing Scenes as Neural Radiance Fields for View Synthesis}},
  year        = {2020},
  booktitle   = {ECCV 2020},
  pages       = {405--421},
  publisher   = {Springer}
}

@article{park2021hypernerf,
  author      = {Park, Keunhong and Sinha, Utkarsh and Hedman, Peter and Barron, Jonathan T. and Bouaziz, Sofien and Goldman, Dan B and Martin-Brualla, Ricardo and Seitz, Steven M.},
  title       = {{HyperNeRF: A Higher-Dimensional Representation for Topologically Varying Neural Radiance Fields}},
  year        = {2021},
  journal     = {ACM TOG},
  volume      = {40},
  number      = {6},
  pages       = {238:1--238:12}
}

@inproceedings{park2021nerfies,
  author      = {Park, Keunhong and Sinha, Utkarsh and Barron, Jonathan T. and Bouaziz, Sofien and Goldman, Dan B and Seitz, Steven M. and Martin-Brualla, Ricardo},
  title       = {{Nerfies: Deformable Neural Radiance Fields}},
  year        = {2021},
  booktitle   = {ICCV 2021},
  pages       = {5865--5874},
  publisher   = {IEEE}
}

@inproceedings{pumarola2021d,
  author      = {Pumarola, Albert and Corona, Enric and Pons-Moll, Gerard and Moreno-Noguer, Francesc},
  title       = {{D-NeRF: Neural Radiance Fields for Dynamic Scenes}},
  year        = {2021},
  booktitle   = {CVPR 2021},
  pages       = {10318--10327},
  publisher   = {IEEE}
}

@inproceedings{shen2024dreammover,
  author      = {Shen, Liao and Liu, Tianqi and Sun, Huiqiang and Ye, Xinyi and Li, Baopu and Zhang, Jianming and Cao, Zhiguo},
  title       = {{DreamMover: Leveraging the Prior of Diffusion Models for Image Interpolation with Large Motion}},
  year        = {2024},
  booktitle   = {ECCV 2024},
  pages       = {336--353},
  publisher   = {Springer}
}

@article{NeRFPlayer,
  author      = {Song, Liangchen and Chen, Anpei and Li, Zhong and Chen, Zhang and Chen, Lele and Yuan, Junsong and Xu, Yi and Geiger, Andreas},
  title       = {{NeRFPlayer: A Streamable Dynamic Scene Representation with Decomposed Neural Radiance Fields}},
  year        = {2023},
  journal     = {IEEE TVCG},
  volume      = {29},
  number      = {5},
  pages       = {2732--2742}
}

@inproceedings{sun20243dgstream,
  author      = {Sun, Jiakai and Jiao, Han and Li, Guangyuan and Zhang, Zhanjie and Zhao, Lei and Xing, Wei},
  title       = {{3DGStream: On-the-Fly Training of 3D Gaussians for Efficient Streaming of Photo-Realistic Free-Viewpoint Videos}},
  year        = {2024},
  booktitle   = {CVPR 2024},
  pages       = {20675--20685},
  publisher   = {IEEE}
}

@inproceedings{voleti2022mcvd,
  author      = {Voleti, Vikram and Jolicoeur-Martineau, Alexia and Pal, Chris},
  title       = {{MCVD - Masked Conditional Video Diffusion for Prediction, Generation, and Interpolation}},
  year        = {2022},
  booktitle   = {NeurIPS 2022},
  volume      = {35},
  pages       = {23371--23385},
  publisher   = {Curran Associates}
}

@article{wang2004image,
  author      = {Wang, Zhou and Bovik, Alan C. and Sheikh, Hamid R. and Simoncelli, Eero P.},
  title       = {{Image Quality Assessment: From Error Visibility to Structural Similarity}},
  year        = {2004},
  journal     = {IEEE TIP},
  volume      = {13},
  number      = {4},
  pages       = {600--612}
}

@inproceedings{wang2023neural,
  author      = {Wang, Cong and Kang, Di and Cao, Yan-Pei and Bao, Linchao and Shan, Ying and Zhang, Song-Hai},
  title       = {{Neural Point-Based Volumetric Avatar: Surface-Guided Neural Points for Efficient and Photorealistic Volumetric Head Avatar}},
  year        = {2023},
  booktitle   = {SIGGRAPH Asia 2023},
  pages       = {50:1--50:12},
  publisher   = {ACM}
}

@inproceedings{wang2025freetimegs,
  author      = {Wang, Yifan and Yang, Peishan and Xu, Zhen and Sun, Jiaming and Zhang, Zhanhua and Chen, Yong and Bao, Hujun and Peng, Sida and Zhou, Xiaowei},
  title       = {{FreeTimeGS: Free Gaussian Primitives at Anytime Anywhere for Dynamic Scene Reconstruction}},
  year        = {2025},
  booktitle   = {CVPR 2025},
  pages       = {21750--21760},
  publisher   = {IEEE}
}

@inproceedings{wang2026retimegs,
  author      = {Wang, Xuezhen and Ma, Li and Shen, Yulin and Wang, Zeyu and Sander, Pedro V.},
  title       = {{RetimeGS: Continuous-Time Reconstruction of 4D Gaussian Splatting}},
  year        = {2026},
  booktitle   = {CVPR 2026},
  pages       = {7340--7350},
  publisher   = {IEEE}
}

@inproceedings{Wu_2024_CVPR,
  author      = {Wu, Guanjun and Yi, Taoran and Fang, Jiemin and Xie, Lingxi and Zhang, Xiaopeng and Wei, Wei and Liu, Wenyu and Tian, Qi and Wang, Xinggang},
  title       = {{4D Gaussian Splatting for Real-Time Dynamic Scene Rendering}},
  year        = {2024},
  booktitle   = {CVPR 2024},
  pages       = {20310--20320},
  publisher   = {IEEE}
}

@inproceedings{wu2024perception,
  author      = {Wu, Guangyang and Tao, Xin and Li, Changlin and Wang, Wenyi and Liu, Xiaohong and Zheng, Qingqing},
  title       = {{Perception-Oriented Video Frame Interpolation via Asymmetric Blending}},
  year        = {2024},
  booktitle   = {CVPR 2024},
  pages       = {2753--2762},
  publisher   = {IEEE}
}

@inproceedings{wu2024reconfusion,
  author      = {Wu, Rundi and Mildenhall, Ben and Henzler, Philipp and Park, Keunhong and Gao, Ruiqi and Watson, Daniel and Srinivasan, Pratul P. and Verbin, Dor and Barron, Jonathan T. and Poole, Ben and Ho{\l}y\'nski, Aleksander},
  title       = {{ReconFusion: 3D Reconstruction with Diffusion Priors}},
  year        = {2024},
  booktitle   = {CVPR 2024},
  pages       = {21551--21561},
  publisher   = {IEEE}
}

@inproceedings{wu2026streamsplat,
  author      = {Wu, Zike and Yan, Qi and Yi, Xuanyu and Wang, Lele and Liao, Renjie},
  title       = {{StreamSplat: Towards Online Dynamic 3D Reconstruction from Uncalibrated Video Streams}},
  year        = {2026},
  booktitle   = {ICLR 2026},
  volume      = {2026},
  pages       = {123114--123137}
}

@inproceedings{wynn2023diffusionerf,
  author      = {Wynn, Jamie and Turmukhambetov, Daniyar},
  title       = {{DiffusioNeRF: Regularizing Neural Radiance Fields with Denoising Diffusion Models}},
  year        = {2023},
  booktitle   = {CVPR 2023},
  pages       = {4180--4189},
  publisher   = {IEEE}
}

@inproceedings{xing2024dynamicrafter,
  author      = {Xing, Jinbo and Xia, Menghan and Zhang, Yong and Chen, Haoxin and Yu, Wangbo and Liu, Hanyuan and Liu, Gongye and Wang, Xintao and Shan, Ying and Wong, Tien-Tsin},
  title       = {{DynamiCrafter: Animating Open-Domain Images with Video Diffusion Priors}},
  year        = {2024},
  booktitle   = {ECCV 2024},
  pages       = {399--417},
  publisher   = {Springer}
}

@article{xing2024tooncrafter,
  author      = {Xing, Jinbo and Liu, Hanyuan and Xia, Menghan and Zhang, Yong and Wang, Xintao and Shan, Ying and Wong, Tien-Tsin},
  title       = {{ToonCrafter: Generative Cartoon Interpolation}},
  year        = {2024},
  journal     = {ACM TOG},
  volume      = {43},
  number      = {6},
  pages       = {245:1--245:11}
}

@article{xu2024representing,
  author      = {Xu, Zhen and Xu, Yinghao and Yu, Zhiyuan and Peng, Sida and Sun, Jiaming and Bao, Hujun and Zhou, Xiaowei},
  title       = {{Representing Long Volumetric Video with Temporal Gaussian Hierarchy}},
  year        = {2024},
  journal     = {ACM TOG},
  volume      = {43},
  number      = {6},
  pages       = {171:1--171:18}
}

@inproceedings{yang2024real,
  author      = {Yang, Zeyu and Yang, Hongye and Pan, Zijie and Zhang, Li},
  title       = {{Real-Time Photorealistic Dynamic Scene Representation and Rendering with 4D Gaussian Splatting}},
  year        = {2024},
  booktitle   = {ICLR 2024},
  volume      = {2024},
  pages       = {9142--9159}
}

@inproceedings{zhang2018the,
  author      = {Zhang, Richard and Isola, Phillip and Efros, Alexei A. and Shechtman, Eli and Wang, Oliver},
  title       = {{The Unreasonable Effectiveness of Deep Features as a Perceptual Metric}},
  year        = {2018},
  booktitle   = {CVPR 2018},
  pages       = {586--595},
  publisher   = {IEEE}
}

@inproceedings{zhang2023extracting,
  author      = {Zhang, Guozhen and Zhu, Yuhan and Wang, Haonan and Chen, Youxin and Wu, Gangshan and Wang, Limin},
  title       = {{Extracting Motion and Appearance via Inter-Frame Attention for Efficient Video Frame Interpolation}},
  year        = {2023},
  booktitle   = {CVPR 2023},
  pages       = {5682--5692},
  publisher   = {IEEE}
}

@inproceedings{zhong2024clearer,
  author      = {Zhong, Zhihang and Krishnan, Gurunandan and Sun, Xiao and Qiao, Yu and Ma, Sizhuo and Wang, Jian},
  title       = {{Clearer Frames, Anytime: Resolving Velocity Ambiguity in Video Frame Interpolation}},
  year        = {2024},
  booktitle   = {ECCV 2024},
  pages       = {346--363},
  publisher   = {Springer}
}

@inproceedings{zhu2024generative,
  author      = {Zhu, Tianyi and Ren, Dongwei and Wang, Qilong and Wu, Xiaohe and Zuo, Wangmeng},
  title       = {{Generative Inbetweening through Frame-Wise Conditions-Driven Video Generation}},
  year        = {2025},
  booktitle   = {CVPR 2025},
  pages       = {27968--27978},
  publisher   = {IEEE}
}

@inproceedings{liao2025hades,
  author={Liao, Zhanfeng and Tu, Hanzhang and Peng, Cheng and Zhang, Hongwen and Zhou, Boyao and Liu, Yebin},
  title={Hades: Human avatar with dynamic explicit hair strands},
  year={2025},
  booktitle={ICCV 2025},
  pages={12318--12327},
  publisher={IEEE}
}


\clearpage

\appendix
\setcounter{secnumdepth}{2}

\twocolumn[{%
  \centering
  {\normalfont\LARGE\bfseries Supplementary Material\par}%
  \vspace{5mm}%
}]
We provide qualitative results, motion field details, initialization efficiency analysis, and evaluation protocols.

\section{Additional Experimental Results}
\label{sec:supp_results}

\begin{figure}[ht]
  \centering
  \includegraphics[width=\columnwidth]{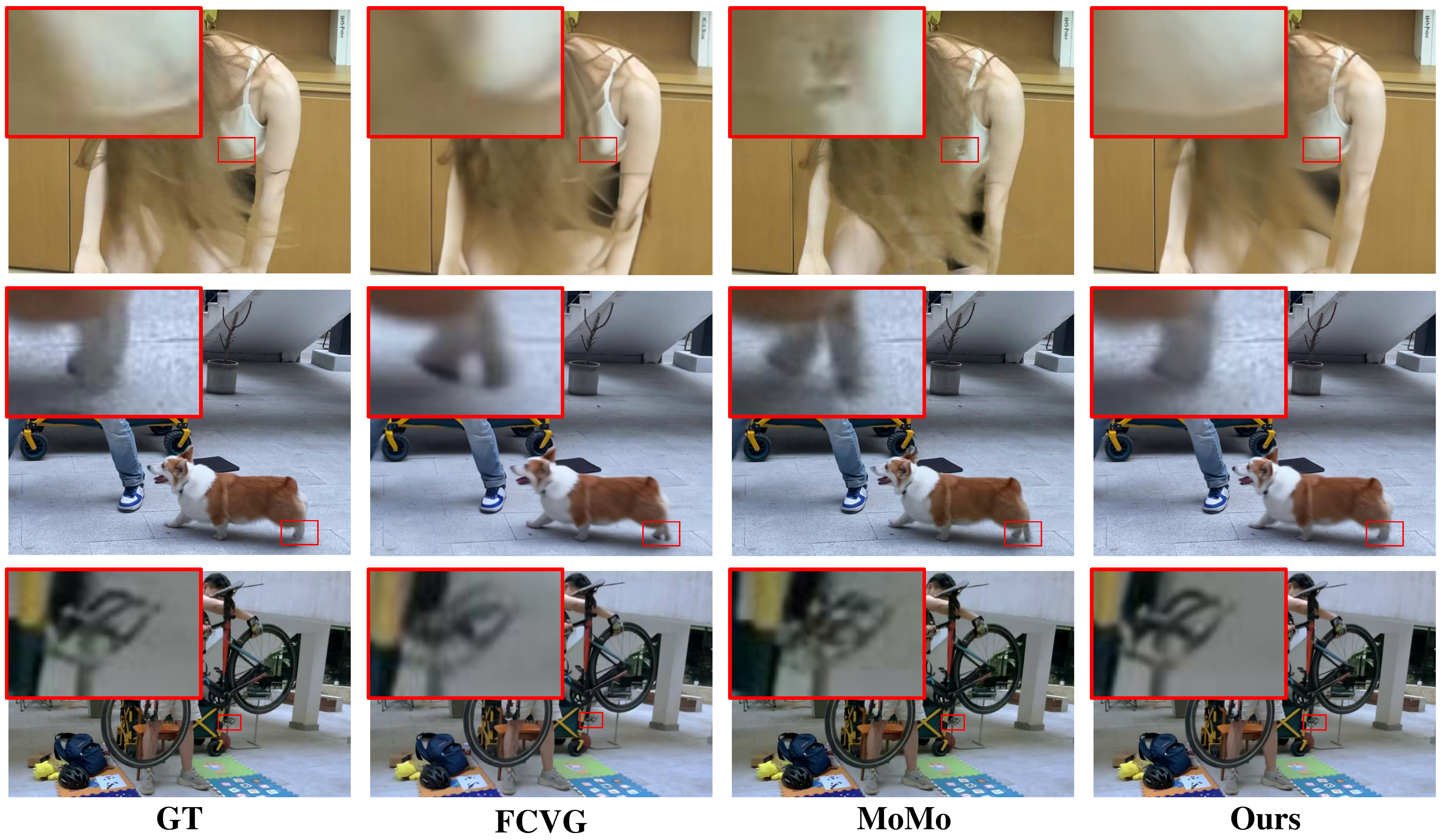}
  \caption{Training-view frame interpolation on SelfCap.}
  \label{fig:sup_2d_selfcap}
\end{figure}

\begin{figure}[ht]
  \centering
  \includegraphics[width=\columnwidth]{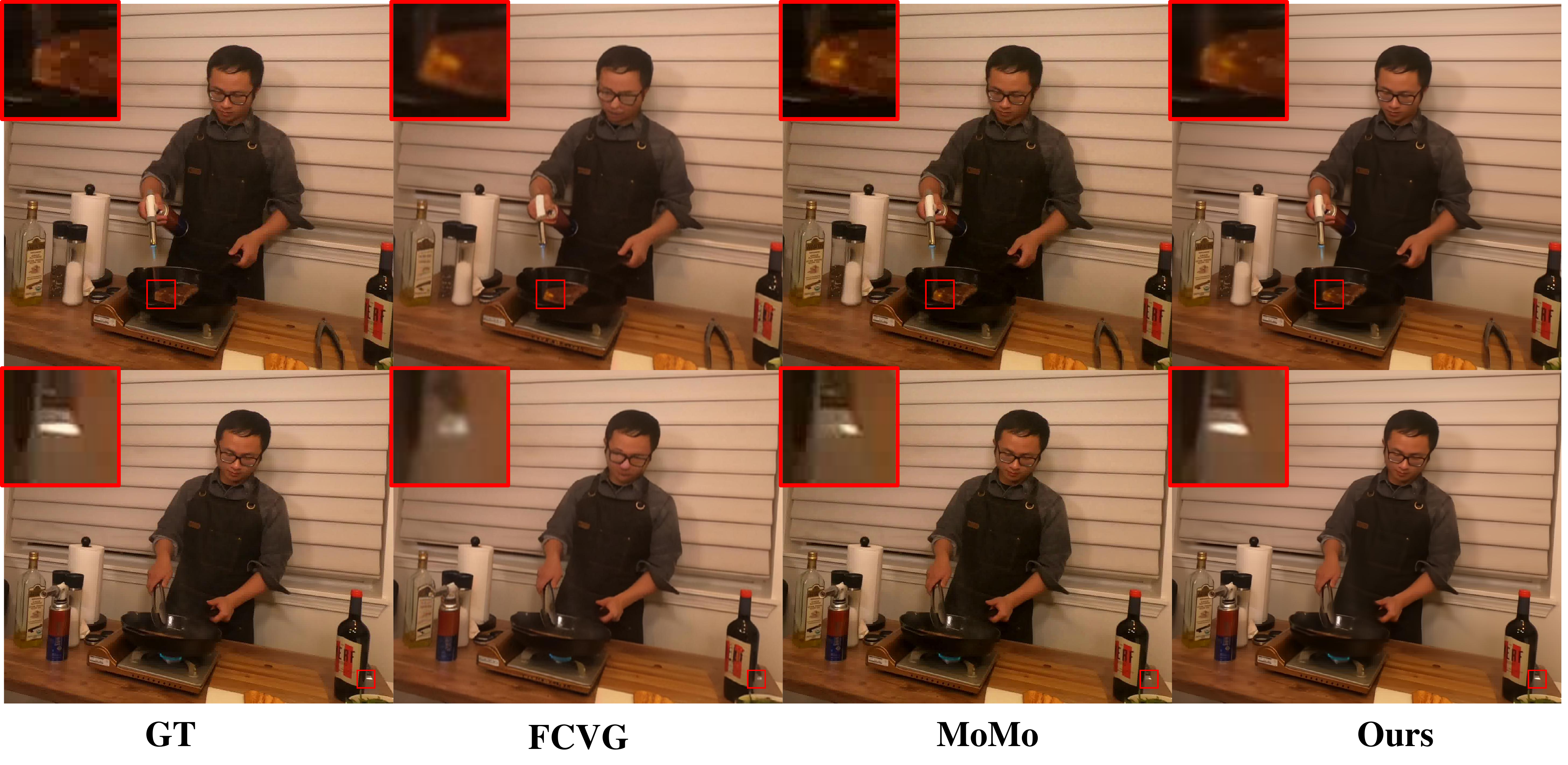}
  \caption{Training-view frame interpolation on Neural3DV.}
  \label{fig:sup_2d_n3v}
\end{figure}

\begin{figure}[ht]
  \centering
  \includegraphics[width=\columnwidth]{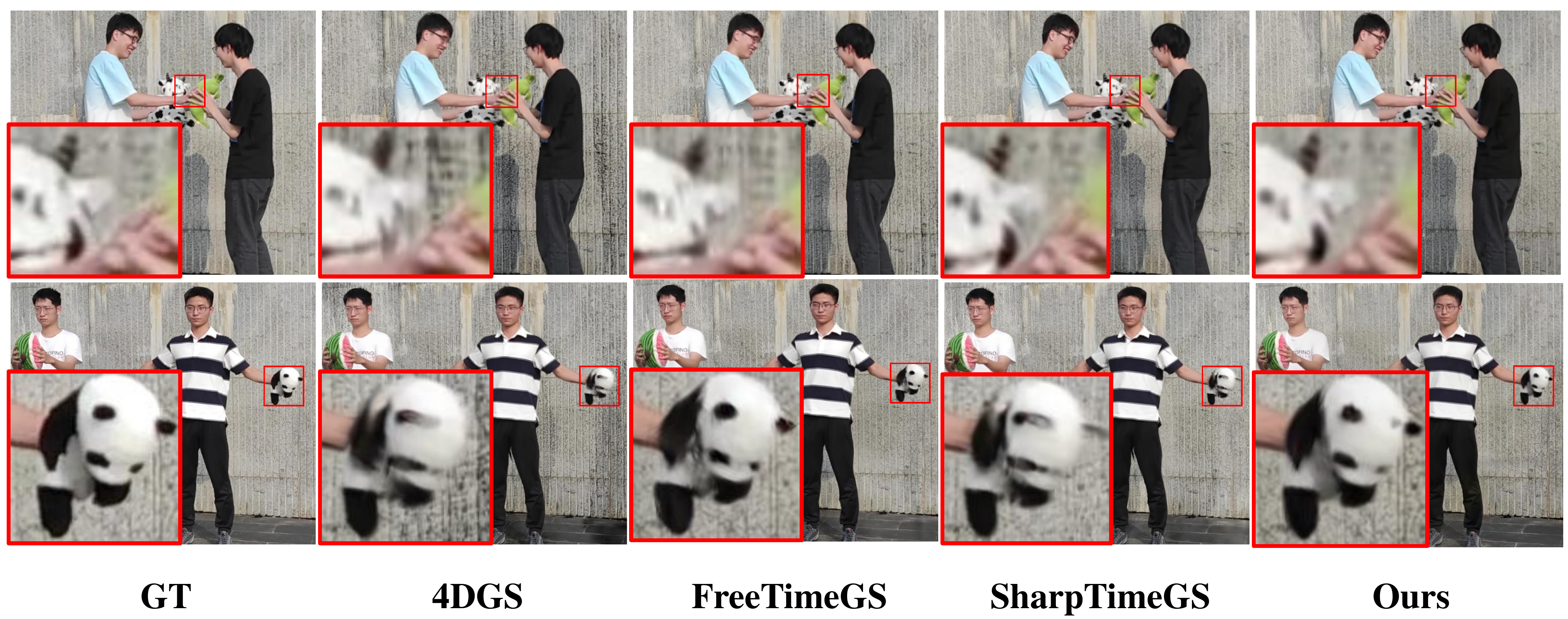}
  \caption{Novel-view temporal interpolation on ENeRF-Outdoor with dynamic 4D Gaussian methods.}
  \label{fig:sup_4dgs_enerf}
\end{figure}

\begin{figure}[ht]
  \centering
  \includegraphics[width=\columnwidth]{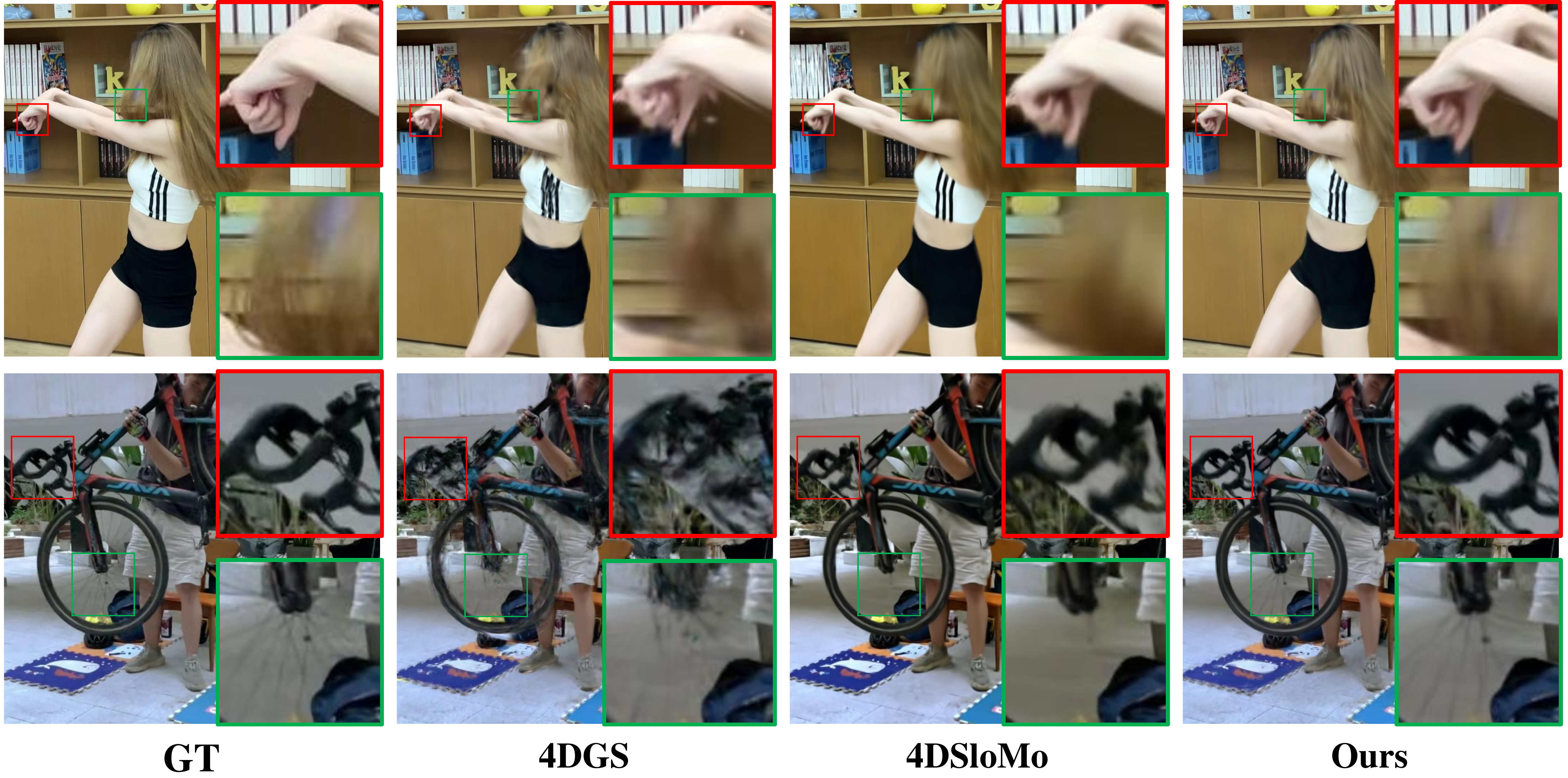}
  \caption{Asynchronous novel-view interpolation on SelfCap, compared with 4DGS and 4DSloMo.}
  \label{fig:sup_slomo_selfcap}
\end{figure}

\begin{figure}[!htbp]
  \centering
  \includegraphics[width=\columnwidth]{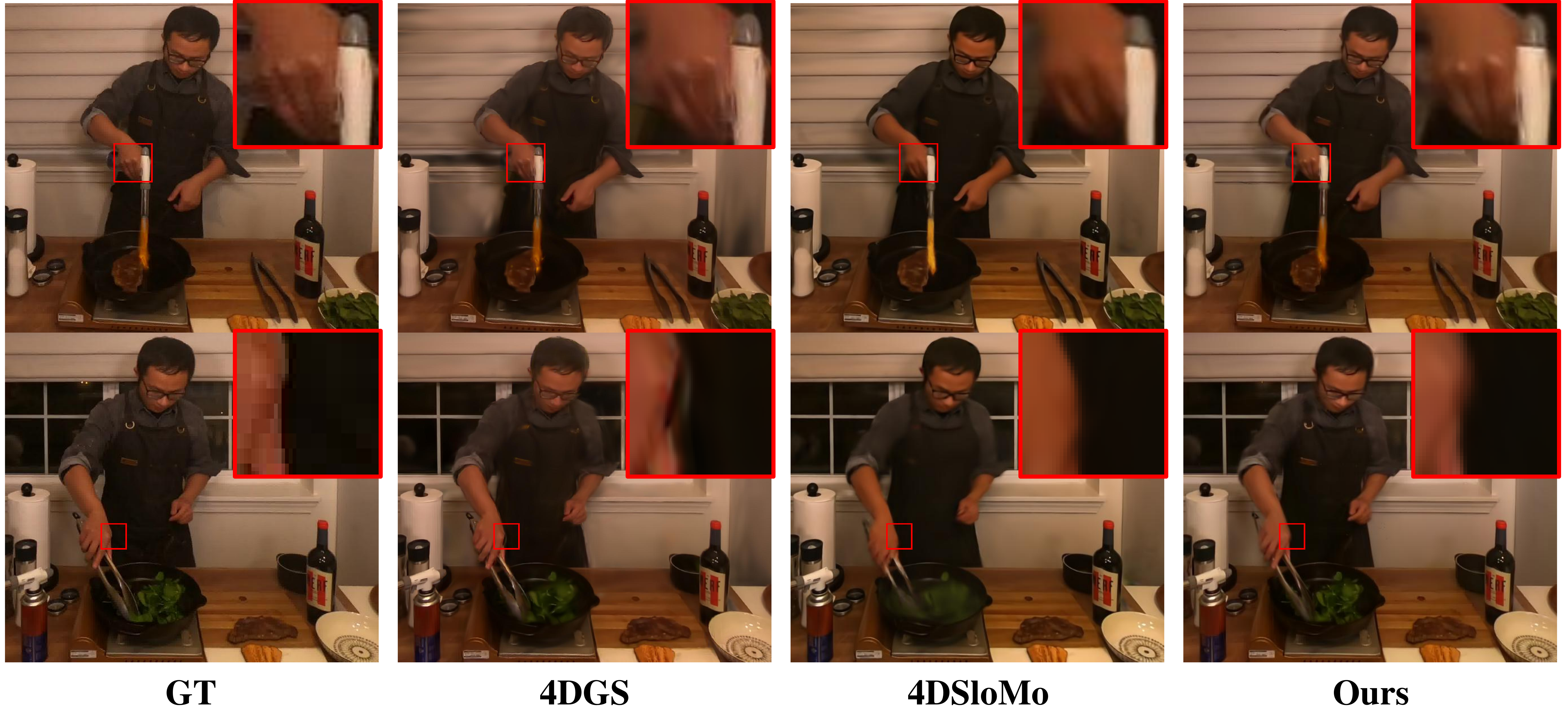}
  \caption{Asynchronous novel-view interpolation on Neural3DV, compared with 4DGS and 4DSloMo.}
  \label{fig:sup_slomo_n3v}
\end{figure}

Figs.~\ref{fig:sup_2d_selfcap} and~\ref{fig:sup_2d_n3v} compare training-view interpolation with MoMo~\cite{lew2024disentangled} and FCVG~\cite{zhu2024generative} on SelfCap~\cite{xu2024representing} and Neural3DV~\cite{li2022neural}. Our method uses multi-view observations, while both baselines use single-view sequences.
Fig.~\ref{fig:sup_4dgs_enerf} compares novel-view temporal interpolation with 4DGS~\cite{yang2024real}, FreeTimeGS~\cite{wang2025freetimegs}, and SharpTimeGS~\cite{liao2026sharptimegs} on ENeRF-Outdoor~\cite{lin2022efficient}.
Figs.~\ref{fig:sup_slomo_selfcap} and~\ref{fig:sup_slomo_n3v} compare asynchronous novel-view interpolation with 4DGS and 4DSloMo~\cite{chen20254dslomo} on SelfCap and Neural3DV.

\begin{table*}[t]
  \centering
  \caption{Initialization interval study on a SelfCap subset. Gaussian counts are in thousands; FPS measures rendering speed.}
  \label{tab:init_interval}
  \setlength{\tabcolsep}{5pt}
  \begin{tabular}{cccccccc}
    \toprule
    $s$
    & Avg. Gaussians (K)
    & Peak Gaussians (K)
    & Training Time (h)$\downarrow$
    & FPS$\uparrow$
    & PSNR$\uparrow$
    & SSIM$\uparrow$
    & LPIPS$\downarrow$ \\
    \midrule
    1 & 553 & 1100 & 2.57 & \textbf{42} & 24.95 & 0.7869 & 0.1608 \\
    2 & 503 & 1021 & 2.42 & 41 & \textbf{25.21} & \textbf{0.8110} & \textbf{0.1516} \\
    3 & \textbf{492} & \textbf{861} & \textbf{2.31} & \textbf{42} & 24.84 & 0.7844 & 0.1633 \\
    \bottomrule
  \end{tabular}
\end{table*}

\section{Time-Conditioned Motion Field}
All Gaussian primitives share a multi-resolution HexPlane~\cite{cao2023hexplane} encoder $\mathcal{H}$ and a lightweight motion decoder $\phi_h$.

\subsection{Multi-Resolution HexPlane Encoder}
Let $\mathcal{Z}=\{(x,y),(x,z),(y,z),(x,t),(y,t),(z,t)\}$ denote the spatial and spatio-temporal plane pairs, and $\mathcal{L}=\{1,2,4,8\}$ the resolution levels. The encoder parameters are
\begin{equation}
\Theta_{\mathcal{H}}=
\bigl\{\Pi_\ell^{(a,b)}\mid(a,b)\in\mathcal{Z},\ \ell\in\mathcal{L}\bigr\}.
\end{equation}
For a Gaussian primitive $G_i$, let $\mathbf{p}_i=(x_i,y_i,z_i)$ denote its position at temporal anchor $u_i$.
Given a normalized query timestamp $t$, we construct the spatio-temporal coordinate $\mathbf{q}_i(t)=(x_i,y_i,z_i,t)$.
At level $\ell$, the feature plane associated with $(a,b)$ is $\Pi_\ell^{(a,b)}\in\mathbb{R}^{32\times N_a^{(\ell)}\times N_b^{(\ell)}}$.
The spatial and temporal resolutions satisfy
\begin{equation}
N_x^{(\ell)}=N_y^{(\ell)}=N_z^{(\ell)}=64\ell,\quad
N_t^{(\ell)}=25.
\end{equation}
Thus, the spatial resolutions are $\{64,128,256,512\}$, while the temporal resolution is fixed at $25$.

At each level, we query the six planes by bilinear interpolation and fuse their features by element-wise multiplication. Concatenating the features across levels gives $\mathcal{H}(\mathbf{p}_i,t)$ as
\begin{equation}
\mathbf{h}_i(t)=
\mathop{\Vert}_{\ell\in\mathcal{L}}
\left[
\bigodot_{(a,b)\in\mathcal{Z}}
\mathcal{I}\bigl(\Pi_\ell^{(a,b)},\mathbf{q}_i^{(a,b)}(t)\bigr)
\right].
\label{eq:supp_hexplane_encoding}
\end{equation}
Here, $\mathbf{q}_i^{(a,b)}(t)$ is the projection of $\mathbf{q}_i(t)$ onto the $(a,b)$ plane, $\mathcal{I}$ denotes bilinear interpolation, $\bigodot$ denotes element-wise multiplication, and $\Vert$ denotes concatenation across levels.

\subsection{Displacement-Coefficient Decoder}
A lightweight MLP $\phi_h$ predicts the time-conditioned displacement coefficient as
\begin{equation}
\mathbf{d}_i(t)=\phi_h\bigl(\mathbf{h}_i(t)\bigr)\in\mathbb{R}^{3}.
\label{eq:supp_displacement_decoder}
\end{equation}
Each level produces a 32-dimensional feature, yielding a 128-dimensional representation after concatenation. The decoder architecture is $128\rightarrow64\rightarrow64\rightarrow3$.
Following the local-anchor formulation in the main paper, we compute the queried position as
\begin{equation}
\mathbf{p}_i(t)=\mathbf{p}_i+\mathbf{d}_i(t)\frac{t-u_i}{\sigma_i}.
\label{eq:supp_local_anchor_motion}
\end{equation}
Here, $\sigma_i$ denotes the primitive's lifespan parameter. Scaling the predicted coefficient by the normalized temporal offset yields the anchor-relative displacement and preserves $\mathbf{p}_i(u_i)=\mathbf{p}_i$. Conditioning $\mathbf{d}_i(t)$ on query time allows the displacement to vary nonlinearly.

All Gaussian primitives share the feature planes and motion decoder. Consequently, spatially and temporally neighboring primitives query nearby or overlapping feature regions, providing an implicit local-coherence prior without explicitly parameterizing independent trajectories.

\section{Effect of the Initialization Interval}

We analyze the interval-based initialization strategy on a single NVIDIA RTX 3090 GPU.
Let $t_k$ denote the timestamp of an observed frame used for initialization, and let $\Delta t$ denote the frame spacing on the corresponding temporal grid. Both use the same temporal coordinates as the query timestamp $t$.
For a primitive initialized from frame $k$, we set
$u_i=t_k$ and $\sigma_i=(2s+1)\Delta t$,
where $s$ is the initialization stride on this grid.
When time is expressed in seconds, $t_k=k/F$ and $\Delta t=1/F$, with $F$ denoting the corresponding frame rate; hence $\sigma_i=(2s+1)/F$.
The settings $s=1$, $s=2$, and $s=3$ initialize anchors at every frame, every other frame, and every third frame, respectively.
At the default $s=2$, the initial lifespan parameter is $5\Delta t$.
Since the temporal support is $[u_i-\sigma_i,u_i+\sigma_i]$, neighboring anchor sets have overlapping supports that enable cross-frame supervision.

We evaluate $s\in\{1,2,3\}$ on a subset of SelfCap.
As shown in Tab.~\ref{tab:init_interval}, increasing the stride reduces the average and peak Gaussian counts and training time, while rendering speed remains between 41 and 42 FPS.
Among the tested strides, $s=2$ achieves the highest PSNR and SSIM and the lowest LPIPS. We therefore use initialization every other observed frame as the default setting.

\section{Dataset Details}

We detail sequence selection, preprocessing, temporal splits, and camera assignments for the three interpolation tasks.

\subsection{Sequence Selection and Preprocessing}
Following FreeTimeGS~\cite{wang2025freetimegs}, we use the first 300 frames of each selected Neural3DV and ENeRF-Outdoor sequence. ENeRF-Outdoor images retain full resolution.
For SelfCap, we use six 60-frame scenes with an image scale of 0.5, except the \textit{bike} sequences, which retain full resolution.

\subsection{Temporal Interpolation Setting}
For novel-view temporal interpolation and training-view frame interpolation, we apply $2\times$ temporal downsampling, using alternating frames for training and the remaining intermediate frames for evaluation.
All compared methods use the same temporal split. In the training-view comparisons, our method uses multi-view observations, while MoMo and FCVG operate on single-view sequences.

\subsection{Evaluation Views}
For novel-view temporal interpolation, we hold out camera \texttt{cam15} for SelfCap and ENeRF-Outdoor, and camera \texttt{cam0} for Neural3DV.
For training-view interpolation, we evaluate camera \texttt{cam13} on all three datasets.

\subsection{Asynchronous Novel-View Interpolation}
Following 4DSloMo~\cite{chen20254dslomo}, we divide the training cameras into four groups and activate one group at each timestamp, with the active group cycling through the four groups over time.
Each training camera therefore retains one frame in four on the temporal grid used for this setting, with staggered offsets across groups, giving 25\% camera coverage at each timestamp.
For Neural3DV, $3\times$ temporal subsampling precedes the four-group assignment, and camera \texttt{cam0} is held out for evaluation.
For SelfCap and ENeRF-Outdoor, we hold out camera \texttt{cam15} and apply the four-group staggered sampling directly.

\end{document}